\documentclass{article}
\usepackage{iclr2027_conference,times}

\usepackage{amsmath,amsfonts,bm}

\def\eqref#1{equation~\ref{#1}}
\def\1{\bm{1}}

\DeclareMathAlphabet{\mathsfit}{\encodingdefault}{\sfdefault}{m}{sl}
\SetMathAlphabet{\mathsfit}{bold}{\encodingdefault}{\sfdefault}{bx}{n}

\usepackage{hyperref}
\usepackage{wrapfig}
\usepackage{url}
\usepackage[pdftex]{graphicx}
\usepackage{subcaption}
\usepackage{float}
\usepackage{xcolor}
\usepackage{colortbl}
\usepackage{multirow}
\usepackage{listings}

\newif\ifshowrev
\showrevfalse
\DeclareRobustCommand{\rev}[1]{\ifshowrev\textcolor{blue}{#1}\else#1\fi}

\title{Interleaving and Process-Supervising \\ Logical Reasoning with Verifiable Reasoning Structure}

\author{
Zhening Li, Renfei Dang, Shujian Huang$^\dagger$ \\
National Key Laboratory for Novel Software Technology, Nanjing University \\
\texttt{\{zheningli,dangrf\}@smail.nju.edu.cn, huangsj@nju.edu.cn}
}

\newcommand{\method}{{VERST}}

\iclrfinalcopy
\begin{document}

\maketitle
\begingroup
\renewcommand{\thefootnote}{}
\footnotetext[1]{$^\dagger$ Corresponding author.}
\endgroup
\fancyhead[L]{}

\begin{abstract}
Large language models have demonstrated strong reasoning capabilities through Reinforcement Learning with Verifiable Rewards ({RLVR}).
However, {RLVR} typically uses outcome correctness as a binary reward and lacks a strict check on the logical validity of intermediate steps, which matters more in logical reasoning.
In this paper, we propose \textbf{\method} (VErifiable Reasoning Structure Training), a training framework that obtains a process supervision signal from a symbolic solver's formal verification.
The framework introduces {VERS}, a verifiable reasoning structure of atomic facts and explicit inferences, which can be easily translated into {SMT-LIB} format and verified by a symbolic solver.
Based on this, our two-stage training applies:
In \textit{Reasoning Structure Learning} stage, the model is trained to generate VERS at each step by supervised fine-tuning.
In the \textit{Process-supervised {RLVR}} stage, reinforcement learning is performed with a reward computed from the formal verification results of the VERS.
On five logical reasoning benchmarks, {\method} improves {Qwen3}-4B-{Instruct}-2507 from $75.2\%$ to $86.5\%$, outperforming {Qwen3}-235B-A22B ($84.2\%$) and becoming competitive with DeepSeek-{V4}-Pro-0813 ($86.8\%$) and {GPT}-5.6-sol ($87.8\%$).
Further analysis shows that it improves reasoning quality and brings the impact to other reasoning domains. Our code is available at \url{https://github.com/NJUNLP/VERST}.
\end{abstract}

\section{Introduction}
\label{sec:intro}

\begin{figure}[t]
\centering
\includegraphics[width=\linewidth]{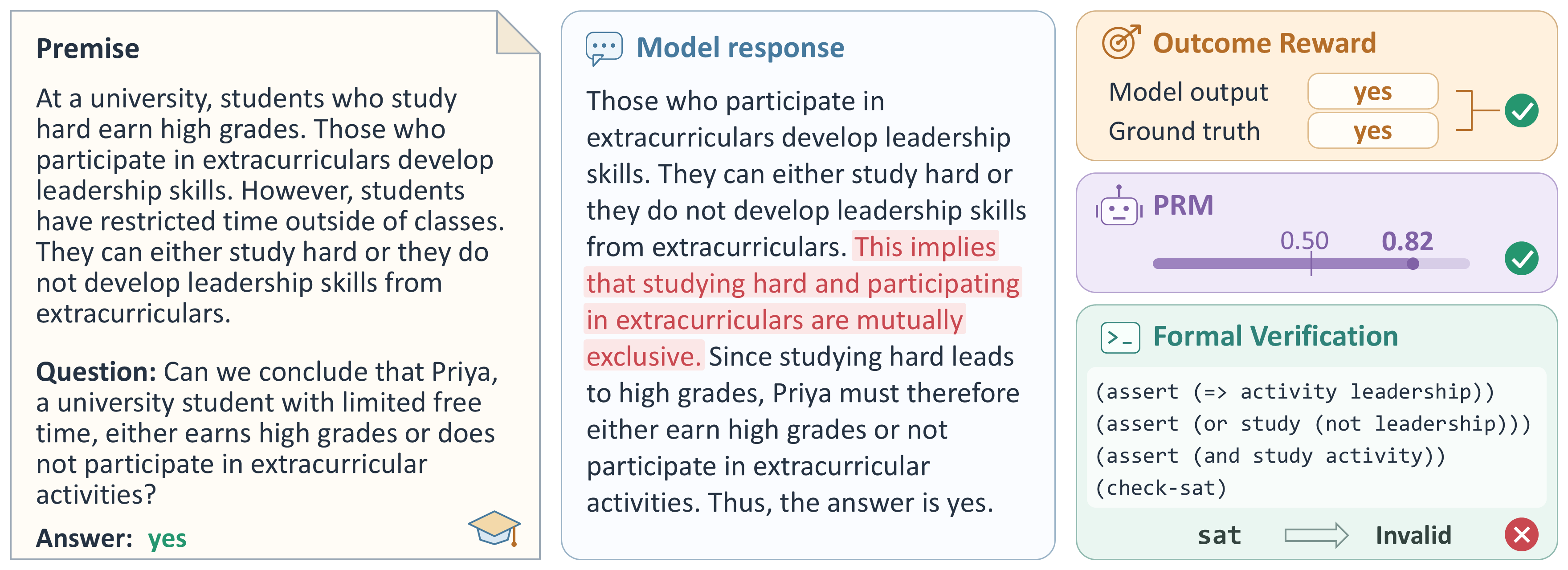}
\caption{\rev{An example from MultilogiEval whose final answer is correct while a middle step is not, highlighted in red.
Outcome reward accepts the response and a process reward model scores it highly, while the formal verification marks the step invalid.}}
\label{fig:example}
\end{figure}

\rev{Reasoning is a core capability of large language models ({LLMs}), which typically generate a step-by-step chain-of-thought to solve reasoning questions~\citep{wei2022chain,kojima2022large}.
In logical reasoning, the model must carry out a multi-step argument, yet its answer is only a truth value or a short label, which can be correct by coincidence~\citep{turpin2023language,lanham2023measuring}. The validity of the argument is therefore what logical reasoning has to establish.
Recent work trains {LLMs} with outcome-based reinforcement learning and reports substantial gains on reasoning tasks~\citep{shao2024deepseekmath,guo2025deepseekr1}.
But outcome supervision does not consider the validity of the argument, leading to ineffectiveness in improving logical reasoning tasks.
Process supervision, such as process reward models ({PRMs}), may bridge this gap by scoring intermediate steps~\citep{lightman2024verify,wang2024mathshepherd,kamoi2026fover}.
However, {PRMs} may score a step by shallow heuristic signals rather than by its logical validity, so it cannot reliably judge the logical validity of a step~\citep{dontsov2026ood}.
Figure~\ref{fig:example} shows one such trace, which both the outcome reward and the process reward accept as correct.}

\rev{Formal tools can reliably judge whether an argument is logically valid, which is what we refer to as formal verification.
However, there is a practical obstacle to using them for training, since such a tool only accepts input in a specific format, while the reasoning of the model is unstructured natural language, so a translator is needed to translate the reasoning into that format.
Approaches that use an {LLM} as the translator are already fairly stable on translating individual atomic facts~\citep{olausson2023linc,pan2023logiclm}, but translating a reasoning step also requires recovering its reasoning structure, and the latter remains challenging~\citep{cabral2026proofflow}.}

In this paper, we propose \textbf{{\method}} (VErifiable Reasoning Structure Training), a framework that addresses these obstacles by introducing the VErifiable Reasoning Structure (VERS), a step-wise structure which organizes each reasoning step into atomic facts and explicit inferences.
\rev{Based on {VERS}, it is simpler for a translator to translate the natural-language reasoning into {SMT-LIB}~\citep{barrett2017smtlib}, a standard input format for {SMT} solvers, without first recovering the reasoning structure.}
{\method} has two stages: (1)~\textbf{Reasoning Structure Learning}: training the model to \rev{generate a {VERS} for each natural-language reasoning step};
(2)~\textbf{Process-supervised {RLVR}}: training the model to improve \rev{its} reasoning with {GRPO}~\citep{shao2024deepseekmath}, \rev{using a reward that combines the outcome reward with a process reward computed from the formal verification of the {VERS}}.

For experiments, we train {Qwen3}-4B-Instruct-2507 with \method, and evaluate it on logical reasoning benchmarks.
The resulting 4B model outperforms {Qwen3}-235B-A22B~\citep{yang2025qwen3}, and is competitive with DeepSeek-{V4}-Pro-0813~\citep{deepseek2026v4} and {GPT}-5.6-sol~\citep{openai2026gpt56} in average accuracy.
It also outperforms models trained with {LogicReward}~\citep{xu2026logicreward} and with {FoVer}~\citep{kamoi2026fover}.
Compared with outcome-only {GRPO} on the same backbone, {\method} improves the \rev{reasoning quality}, not only the final answer.

In summary, our main contributions are as follows:
\begin{itemize}
\item 
\rev{Designing {VERS}, a verifiable reasoning structure that is easier to translate into the {SMT-LIB} format for formal verification than unstructured natural language.}
\item 
\rev{Proposing {VERST}, a two-stage training method based on {VERS} that obtains a step-level process supervision signal from formal verification and uses it in {RLVR}.}
\item
\rev{Training a 4B model that outperforms a model from the same family roughly 50 times its size and surpasses existing training methods.}
\item 
\rev{Conducting empirical analyses of each component of {\method} and demonstrate its generalization to unseen datasets and its effect on other reasoning domains.}
\end{itemize}

\section{Related Work}
\label{sec:related}

\subsection{Improving Logical Reasoning with Systematic Procedures}
\label{sec:related-structure}
Some works improve logical reasoning by making the model follow a systematic procedure with explicit stages rather than generating a free-form chain.
{SymbCoT}~\citep{xu2024symbcot} prompts the model to follow a fixed pipeline of translation, planning, solving, and verification.
Chain of Logic~\citep{servantez2024chain} forms a decompose-solve-recompose tree.
{LAMBADA}~\citep{kazemi2023lambada} organizes inference as a backward chain from the goal to the facts.
{Aristotle}~\citep{xu2025aristotle} guides the model to decompose and search like a symbolic solver.
These methods can make the reasoning more systematic, but they are mostly based on prompting or architectural design and are not training methods.

\subsection{Improving Logical Reasoning with \rev{Formal tools}}
\label{sec:related-formal}
\rev{Formal tools, such as theorem provers and solvers, perform inference with rigid logical rules,} and have therefore been widely used in logical reasoning research.

They can be used at test time: {Logic}-{LM}~\citep{pan2023logiclm} and {LINC}~\citep{olausson2023linc} translate natural-language premises into first-order formulas and call a theorem prover to carry out the deduction.
However, this does not improve the model's own logical reasoning capability.

They can also be used during training to synthesize supervision data.
{Logic}-{Thinker}~\citep{wen2025logicthinker} turns solver executions into concise chains for supervised fine-tuning({SFT}).
{FoVer}~\citep{kamoi2026fover} uses {Z3} and Isabelle to label formal reasoning steps and then trains a {PRM} to score informal traces.
{VeriCoT}~\citep{feng2025vericot} and {LogicReward}~\citep{xu2026logicreward} formalize unconstrained natural language steps, check them with a formal verifier, and use the results to construct {SFT} and {DPO} data for offline training.
Compared to these offline methods, our framework enables \rev{step-wise formal verification} for each on-policy rollout.

\section{Method}
\label{sec:method}

In this section, we introduce the {\method} framework.
We first detail the design of the \rev{verifiable reasoning structure}, and then introduce our two-stage training framework.

\subsection{the Verifiable Reasoning Structure (VERS)}
\label{sec:method-structure}

\subsubsection{Definition}
\label{sec:method-definition}

The structured \rev{reasoning trace} $r$ is defined to be a sequence of $T$ steps and a final answer $a$:
\[
r=((n_1,s_1),\ldots,(n_T,s_T),a)
\]
where $n_i$ is the natural-language reasoning of step $i$, and $s_i$ is the VERS of that step;
$a$ is the final answer. 

\begin{figure}[H]
\centering
\includegraphics[width=\linewidth]{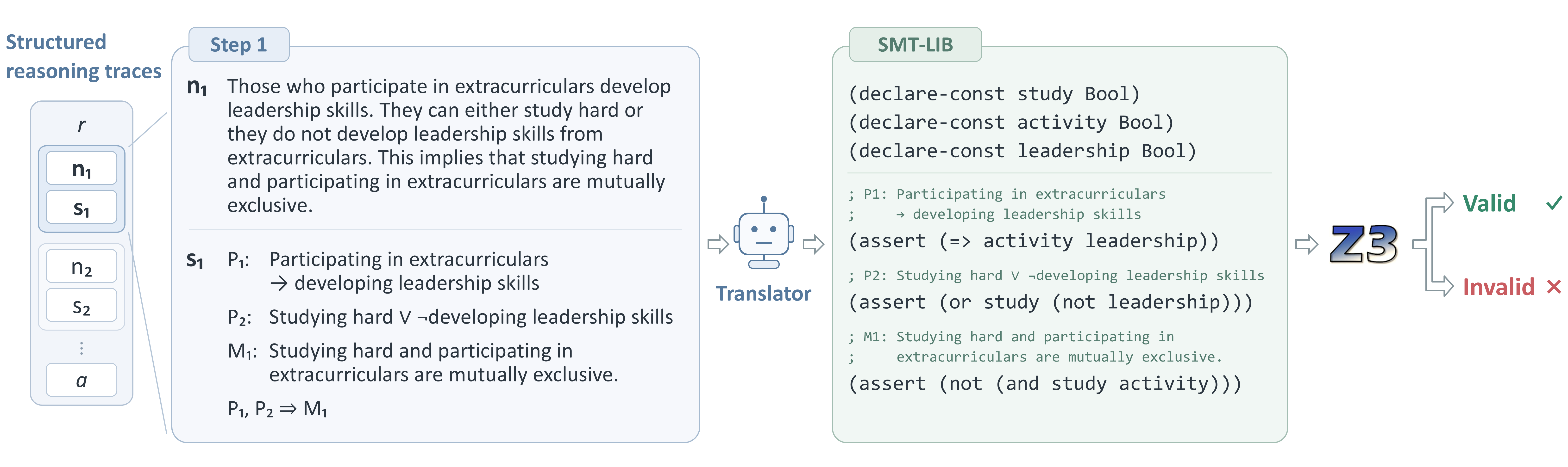}
\caption{\rev{Formal verification of a VERS example from MultilogiEval.
Each reasoning step consists of a natural-language statement $n_i$
and its structured representation $s_i$.
The first step shows how $n_1$ is represented as premises
$P_1$, $P_2$ and an intermediate conclusion $M_1$ in $s_1$.
These are translated into corresponding SMT-LIB assertions,
and Z3 checks whether the premises support the conclusion.}}
\label{fig:vers-verification}
\end{figure}

\rev{Even within a single reasoning step, natural-language reasoning may mix several facts with the inferences among them, which makes the step hard to translate without first recovering its structure.} In comparison, VERS \rev{records the reasoning structure explicitly in two kinds of lines}:
\begin{itemize}
\item a \emph{fact} line ($\mathit{id}\colon \varphi$): binds an identifier $id$ to one atomic fact $\varphi$;
\item an \emph{inference} line ($\mathit{id}_1,\ldots,\mathit{id}_k \Rightarrow \mathit{id}_t$): claims the entailment of the target fact $\mathit{id}_t$ from the set of source facts $S={\{\mathit{id}_1,\ldots,\mathit{id}_k\} }$.
\end{itemize}
With these lines, the facts and inferences of the reasoning are presented clearly. \rev{Figure~\ref{fig:vers-verification} shows the {VERS} of one step together with its verification, which we detail next.}
Further details of the {VERS} design are given in Appendix~\ref{app:structure}.

\subsubsection{\rev{Translation and} Verification}
\label{sec:method-verification}

The VERS \rev{is then translated into the {SMT-LIB} format for formal verification}.
\rev{For each fact line, the atomic fact is usually a first-order statement that the translator maps to a single {SMT-LIB} assertion.
Less often, it is a natural-language statement about the problem or about the reasoning itself, which is more common in responses whose answer is Unknown.
Such a statement cannot be expressed in {SMT-LIB}, so the translator outputs the placeholder \texttt{UNFORM} for it and inferences that cite it skip the verification.
For the second case, Appendix~\ref{app:unknown} illustrates it in detail with a complete Unknown example.}
Empirically, a 4B model trained on a small set of translations from facts to {SMT-LIB} assertions distilled from a stronger teacher, performs reasonably well. 
The translation prompt is given in Appendix~\ref{app:prompt-translate}.

\rev{For each inference line that cites no \texttt{UNFORM} fact, verification proceeds in two steps.
The {SMT} solver, {Z3}~\citep{deMoura2008z3}, first asks whether $S$ is satisfiable. If it is not, the premises contradict each other, and the step is judged invalid.
Otherwise, {Z3} checks whether $S\cup\{\neg\mathit{id}_t\}$ is satisfiable: unsatisfiable means that $S$ entails $\mathit{id}_t$ and the inference is valid, while satisfiable gives a case in which $S$ holds and $\mathit{id}_t$ does not, so the inference is invalid.}

\subsubsection{VERS Reward}
To encourage more valid inferences, the reward for a given step is intuitively related to the ratio of valid inferences in the current step. However, there are two situations that need special attention\rev{, and we add a check for each}.

\paragraph{\rev{Consistency Check}}
\rev{Since the verification is performed on $s_i$ rather than on $n_i$, the verification signal may be distorted when the two do not present exactly the same reasoning. Over RL training this can be amplified, so the quality of $n_i$ cannot be expected to rise together with the reward.
Thus, we employ an off-the-shelf LLM to judge, for every non-empty step, whether $s_i$ is consistent with $n_i$, following the prompt in Appendix~\ref{app:prompt-consist}, and a step is verified and rewarded only if the two are consistent.}

\paragraph{\rev{Active Inference Check}}
A reasoning step may contain logically valid inferences that do not contribute to the final answer, and rewarding them does not necessarily lead to a better logical reasoning.
Thus, we track from the fact of answer $a$ and mark the inferences and facts that support it as \emph{active}. Inferences and facts that support \emph{active} facts are marked as \emph{active} recursively, while the rest are marked as \emph{dead}.
The positive reward is thus restricted to \emph{active} inferences that help to reach the answer.

\rev{Both checks} are critical for preventing reward hacking during RL. Formally, let $E_i$ be the inferences declared in step $i$, and let $E_i^{\mathrm{ok}}\subseteq E_i$ be the inferences that are active and logically valid. The process reward of step $i$ is defined as:
\begin{equation}
\label{eq:pr}
  \mathrm{R_{VERS}}(s_i,n_i) =
  \begin{cases}
    0 & \text{if $s_i$ is empty, or inconsistent with $n_i$},  \\
    \dfrac{|E_i^{\mathrm{ok}}|}{|E_i|} & \text{otherwise}.
  \end{cases}
\end{equation}

\subsection{VERS Training (VERST)}
\begin{figure*}[t]
\begin{center}
\includegraphics[width=\textwidth]{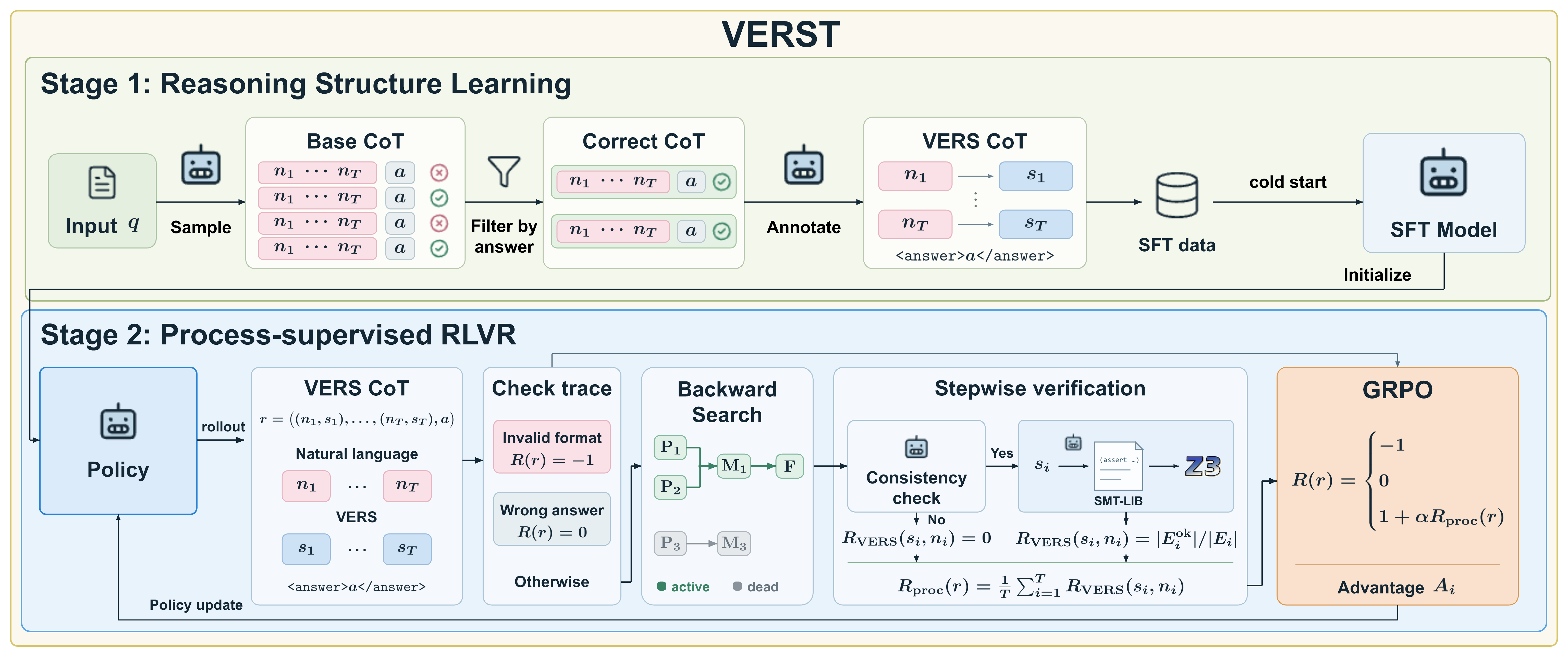}
\end{center}
\caption{The two stages of {\method}.
\rev{Reasoning Structure Learning trains the model to generate reasoning traces with {VERS}.
Process-supervised {RLVR} computes the reward from the formal verification results on {VERS} and updates the policy with {GRPO}.}}
\label{fig:pipeline}
\end{figure*}

Asking the model to \rev{generate VERS while reasoning} is non-trivial. We design \rev{a two-stage training procedure}, which first builds on structure learning and \rev{then uses the formal verification results as a process supervision signal to improve logical reasoning} (Figure~\ref{fig:pipeline}).

\subsubsection{Reasoning Structure Learning}
\label{sec:method-sft}
Even with a detailed prompt, a base instruction model does not generate {VERS} reliably.
\rev{On-policy sampling would therefore almost never yield rollouts with {VERS} that can be verified.}
Thus, we first train the model to generate the above structured reasoning traces.

The idea is to rewrite the base model's own reasoning into {VERS} instead of distilling the structured reasoning traces from other models, so the task in this stage is much simpler: only learning the {VERS}, without changing its own reasoning.

We sample step-by-step chain-of-thoughts (CoT) from the base model.
\rev{To obtain {VERS} that are reliable enough to serve as supervised targets, we use an LLM with strong language understanding as the annotator.}
\rev{Following the prompt in Appendix~\ref{app:prompt-annotate}, we pass the whole CoT, with the index of each step, to the annotator in one call, and it returns one {VERS} block per index. Each block records only the facts and inferences that already occur in that step's reasoning, and is empty when the step contains no fact-to-fact inference.}

\rev{These {VERS} blocks are then merged back onto the original CoT to construct structured reasoning traces.} 
Each VERS is written inside a \texttt{<structure>} tag \rev{after each step}, and the answer is written inside a \texttt{<answer>} tag after the last step.
Performing supervised fine-tuning on these structured reasoning traces teaches the model to generate the reasoning with {VERS} and yields the starting policy for reinforcement learning. Appendix~\ref{app:example} shows one structured reasoning trace.

\subsubsection{Process-supervised {RLVR}}
\label{sec:method-reward}
In this stage, we focus on enhancing the model's reasoning with the guidance of the verifiable reward. 
To keep the training process on track, it is critical that the model follows the previously defined format. We also consider the outcome reward so that a valid inference leading to an incorrect answer will not be encouraged.

For a structured reasoning trace $r$, its reward considers the following conditions.

\paragraph{Format Validity.} Each $s_i$ in $r$ must follow the VERS format defined in Section~\ref{sec:method-definition}, otherwise the reasoning structure cannot be extracted, and the verification cannot run. If any $s_i$ fails to follow the format, $r$ receives a negative reward of -1.

\paragraph{Outcome Reward.}
The final answer must be correct; otherwise the reward is 0.

\paragraph{Final Reward.}
The final reward for the whole reasoning trace is the combination of the process reward, format validity and the outcome reward.
\begin{equation}
  R(r) =
  \begin{cases}
    -1 & \text{if format validity fails}, \\
    0 & \text{if answer of $r$ is incorrect}, \\
    1 + \alpha R_{\mathrm{proc}}(r) & \text{otherwise}.
  \end{cases}
\label{eq:reward}
\end{equation}
where $R_{\mathrm{proc}}(r)=\frac{1}{T}\sum_{i=1}^{T}R_\mathrm{VERS}(s_i,n_i)$; and $\alpha>0$ is a fixed weight.
The policy initialized from Section~\ref{sec:method-sft} is trained with the above reward with {GRPO}, \rev{where the process reward on {VERS} encourages the policy to produce logically valid inferences}.

\section{Experiments}
\label{sec:experiments}

\subsection{Experimental setup}
\paragraph{Datasets.}
Experiments use five logical reasoning datasets: {QMFOL}~\citep{zheng2026qmfol}, {FOLIO}~\citep{han2024folio}, MultiLogiEval~\citep{patel2024multilogieval}, ProofWriter~\citep{tafjord2021proofwriter}, and ProverQA~\citep{qi2025proverqa}.
Training and test sets are randomly and uniformly sampled from them, with $5{,}003$ and $1{,}304$ examples in total.
Details of the datasets and of the sampling are given in Appendix~\ref{app:data}.

\paragraph{Baselines.}
Baselines include existing models and other training methods.
The existing models are {Qwen3}-8B, {Qwen3}-14B, {Qwen3}-235B-A22B~\citep{yang2025qwen3}, DeepSeek-{V4}-Flash-0731, DeepSeek-{V4}-Pro-0813~\citep{deepseek2026v4}, and {GPT}-5.6-sol~\citep{openai2026gpt56}.
They are released models used for inference under a standard chain-of-thought prompt.
The other training methods are {LogicReward}~\citep{xu2026logicreward}, {FoVer}~\citep{kamoi2026fover}, and Outcome {RL}.
\rev{{LogicReward} and {FoVer} are existing work; Outcome {RL} follows a standard outcome-based RL implementation.}
All three are trained on the same backbone and the same training set as {\method}.
More details of baselines are given in Appendix~\ref{app:baseline}.

\paragraph{Implementation and evaluation.}
We use Qwen3-4B-Instruct-2507~\citep{yang2025qwen3} as the backbone model.
For each question in the training set, we sample four responses, and then use DeepSeek-V4-Flash-0731~\citep{deepseek2026v4} as the annotator to obtain reasoning traces with {VERS}.
The Reasoning Structure Learning stage then applies full-parameter SFT with LLaMA-Factory~\citep{zheng2024llamafactory}, while the Process-supervised RLVR stage employs GRPO via the veRL framework~\citep{sheng2025hybridflow}.
Both the translator and the consistency judge, used by the reward computation pipeline, are built on the Qwen3-4B-Instruct-2507.
The translator, which we refer to as Translator-4B, is trained with LoRA~\citep{hu2022lora} on translations distilled from DeepSeek-V4-Flash-0731.
The consistency judge is an off-the-shelf model guided only by a judgment prompt.
We set the weight $\alpha$ in Equation~\ref{eq:reward} to $0.5$.
At test time, the final answer is extracted and scored by exact match.
For reasoning models, reasoning mode is enabled at the default reasoning effort.
Further implementation and evaluation settings are given in Appendix~\ref{app:exp-details}.

\subsection{Main results}
\label{sec:main-results}

Table~\ref{tab:main} reports exact-match accuracy on the five test sets. The results show the following main points.

\begin{table}[t]
\centering
\renewcommand{\arraystretch}{1.15}
\setlength{\tabcolsep}{5pt}
\small
\begin{tabular}{lcccccc}
\hline
Model & QMFOL & FOLIO & MultiLogiEval & ProofWriter & ProverQA & Avg. \\
\hline
\multicolumn{7}{l}{\textit{\textcolor{black!40}{Backbone model}}} \\
{Qwen3}-4B-Instruct-2507 & 57.0 & 77.6 & 76.2 & 89.2 & 75.8 & 75.2 \\
\hline
\rowcolor{black!8}
\multicolumn{7}{l}{\textit{\textcolor{black!40}{Our method}}} \\
\rowcolor{black!8}
\textbf{\method} & 78.5$^*$ & 83.3 & 91.2 & 95.3 & 84.2 & 86.5 \\
\hline
\multicolumn{7}{l}{\textit{\textcolor{black!40}{Other methods}}} \\
{LogicReward}~\citep{xu2026logicreward} & 68.3 & 81.4 & 82.7 & 91.7 & 79.0 & 80.6 \\
{FoVer}~\citep{kamoi2026fover} & 74.9 & 85.3 & 82.5 & 95.1 & 83.2 & 84.2 \\
Outcome {RL} & 72.1 & 82.8 & 84.8 & 93.6 & 84.2 & 83.5 \\
\hline
\multicolumn{7}{l}{\textit{\textcolor{black!40}{Same-family models}}} \\
{Qwen3}-8B & 68.8 & 81.7 & 80.1 & 94.8 & 84.4 & 82.0 \\
{Qwen3}-14B & 74.3 & 84.2 & 75.3 & 94.0 & 81.8 & 81.9 \\
{Qwen3}-235B-A22B & 79.7 & 82.8 & 81.3 & 93.3 & 83.7 & 84.2 \\
\hline
\multicolumn{7}{l}{\textit{\textcolor{black!40}{Online models}}} \\
DeepSeek-{V4}-Flash-0731 & 86.7 & 82.4 & 78.0 & 95.3 & 81.7 & 84.8 \\
DeepSeek-{V4}-Pro-0813 & 90.3 & 84.3 & 80.7 & 96.0 & 82.7 & 86.8 \\
GPT-5.6-sol & 94.0 & 77.0 & 85.7 & 99.0 & 83.3 & 87.8 \\
\hline
\end{tabular}
\vspace{4pt}
\caption{Exact-match accuracy on five logical reasoning benchmarks.}
\label{tab:main}
\end{table}

\textbf{The 4B \rev{model trained with {VERST}} matches much larger models.}
{\method} improves the average accuracy of {Qwen3}-4B-Instruct-2507 by $11.3$ points.
It outperforms {Qwen3}-235B-A22B by $2.3$ points and DeepSeek-{V4}-Flash-0731 by $1.7$ points.
The gain is most impressive on MultiLogiEval, where the 4B model is even better than DeepSeek-{V4}-Pro-0813 and GPT-5.6-sol.
On the other hand, although the improvement on {QMFOL} (marked $^*$) is also quite strong (+21.5),  it still falls behind on-line models.
We notice that among the five benchmarks, {QMFOL} has the most premises and the deepest nesting, so a correct structure is harder to emit, and the process reward scored on that structure provides less reliable supervision.
Compared to stronger models such as DeepSeek-{V4}-Pro-0813 and {GPT}-5.6-sol, the 4B backbone remains weaker on these harder items. The gap may be limited by the capacity of the base model.

\textbf{VERST outperforms existing training methods under the same setting.}
\rev{{\method} achieves the highest average accuracy among {LogicReward}, {FoVer}, and Outcome {RL} under the same backbone and training data.
This indicates that process supervision from a symbolic solver provides a strong learning signal grounded in the strictness of formal verification.
Meanwhile, the on-policy training yields sustained performance gains throughout optimization.}

\section{Analysis}
\label{sec:analysis}

\subsection{\rev{{VERS} improves formalization success rate}}
\label{sec:structure-ness}

The proportion of steps that can be formalized determines how much verification signal the solver can provide.
{VERS} facilitates formalization by organizing each reasoning step into atomic facts and explicit inferences.
We therefore compare this proportion on direct formalization of natural language and on formalization based on {VERS}.

To measure this, we randomly sample $100$ pairs of natural language step and its corresponding {VERS} structure, and formalize the two separately using DeepSeek-{V4}-Pro-0813 as the translator.
\rev{The formalization success rate is the proportion of steps translated into valid {SMT-LIB} format,} which means the solver can verify them.
As shown in Figure~\ref{fig:vers-easy}, with DeepSeek-{V4}-Pro-0813, formalization based on {VERS} reaches $97.0\%$, against $82.0\%$ for direct formalization of natural language.
The translator no longer has to extract the facts and inferences from the text, and can therefore formalize the step more often.
We further replace the translator with Translator-4B, which is trained with LoRA on translations distilled from DeepSeek-{V4}-Flash-0731 and is actually applied in {\method}. It still reaches $93.0\%$ on the {VERS} structures, while direct formalization of the natural language falls to $17.0\%$. This fully shows the advantage of the {VERS} design for formalization.

\subsection{\rev{Impact of the two-stage training in {VERST}}}
\label{sec:sft-format}

\rev{To evaluate the contribution of each stage, we record format validity (the proportion of responses whose VERS follows the format of Section~\ref{sec:method-definition}) and answer accuracy after every stage.}

\begin{figure*}[t]
\centering
\begin{minipage}[t]{0.48\textwidth}
\centering
\includegraphics[width=\linewidth]{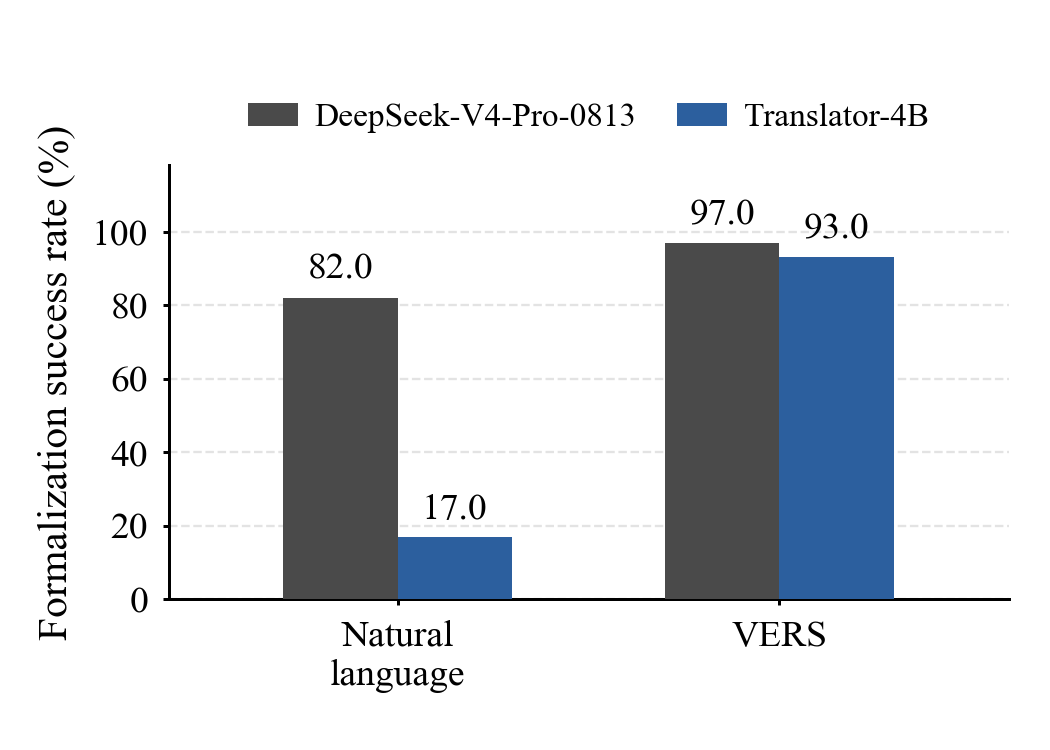}
\caption{\rev{Formalization success rate of the natural language and the {VERS}, with DeepSeek-{V4}-Pro-0813 and Translator-4B.}}
\label{fig:vers-easy}
\end{minipage}\hfill
\begin{minipage}[t]{0.48\textwidth}
\centering
\includegraphics[width=\linewidth]{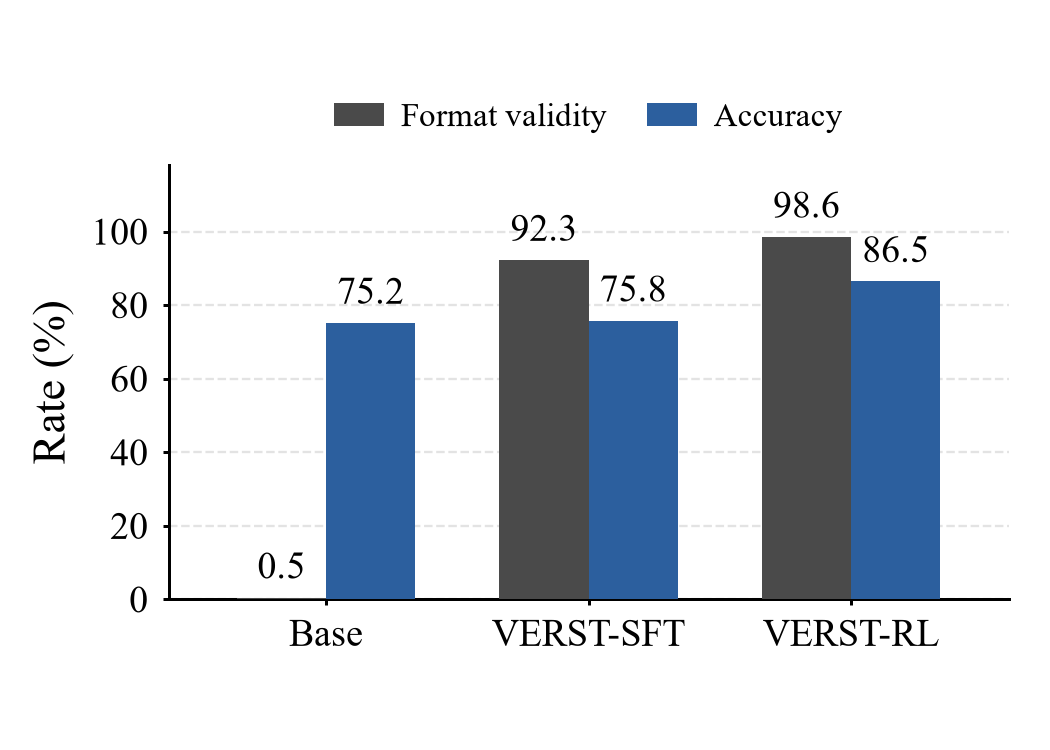}
\caption{\rev{Format validity and accuracy for the base model and after each stage of training.}}
\label{fig:two-stage}
\end{minipage}
\end{figure*}

\rev{As shown in Figure~\ref{fig:two-stage}, Reasoning Structure Learning ({VERST}-SFT) raises format validity substantially while accuracy is almost unchanged.
This shows that the SFT cold start is necessary for teaching the model to emit {VERS}, since without this initialization the Base almost never emits a valid {VERS} and formal verification cannot run.
Process-supervised {RLVR} ({VERST}-RL), in turn, raises accuracy substantially and further improves format validity, indicating that formal verification provides an effective process signal for policy optimization.}

\subsection{{VERST} improves reasoning quality}
\label{sec:process}

\rev{Outcome-based {RLVR} rewards correct final answers, but this signal alone does not fully reflect reasoning quality.
We therefore compare the reasoning quality of {\method}, Base, and Outcome {RL} along four dimensions: Validity, Faithfulness, Completeness, and Conciseness.}

\rev{We randomly sample 100 items from the five test sets, each answered correctly by all three models.
For a fair comparison of natural-language reasoning, we remove the structure blocks from {\method}'s outputs and use the full outputs of Base and Outcome {RL}.
DeepSeek-{V4}-Pro-0813 evaluates each response along the four dimensions using a fixed 1--5 rubric.
Appendix~\ref{app:process} provides the rubric.}

\begin{table}[H]
\centering
\renewcommand{\arraystretch}{1.15}
\setlength{\tabcolsep}{4pt}
\small
\begin{tabular}{lccccc}
\hline
\multirow{2}{*}{Model} & \multicolumn{4}{c}{Reasoning quality} & \multirow{2}{*}{Avg.} \\
\cline{2-5}
& Validity & Faithfulness & Completeness & Conciseness & \\
\hline
Base & 4.26 & 3.74 & 4.68 & 2.76 & 3.86 \\
Outcome {RL} & 4.04 & 3.90 & 4.51 & 2.57 & 3.76 \\
\rowcolor{black!8}
\textbf{\method} & 4.45 & 4.02 & 4.73 & 3.13 & 4.08 \\
\hline
\end{tabular}
\vspace{4pt}
\caption{Reasoning quality scores on 100 correct responses.}
\label{tab:process}
\end{table}

\rev{As shown in Table~\ref{tab:process}, Outcome {RL} has lower average reasoning quality than Base, whereas {\method} outperforms both baselines on all four dimensions.
These results demonstrate that {\method}'s process supervision signal, based on strict formal verification, effectively improves the model's reasoning quality.}

\subsection{\rev{Consistency check and Active inference check prevent reward hacking}}
\label{sec:consistency}

\rev{To study the role of each check in the {VERS} Reward, we ablate the two checks separately, train each variant under identical settings, and score the model's reasoning after every epoch with the rubric and judge of Section~\ref{sec:process}.}

\begin{figure*}[t]
\centering
\begin{subfigure}[t]{0.48\textwidth}
\centering
\includegraphics[width=\linewidth]{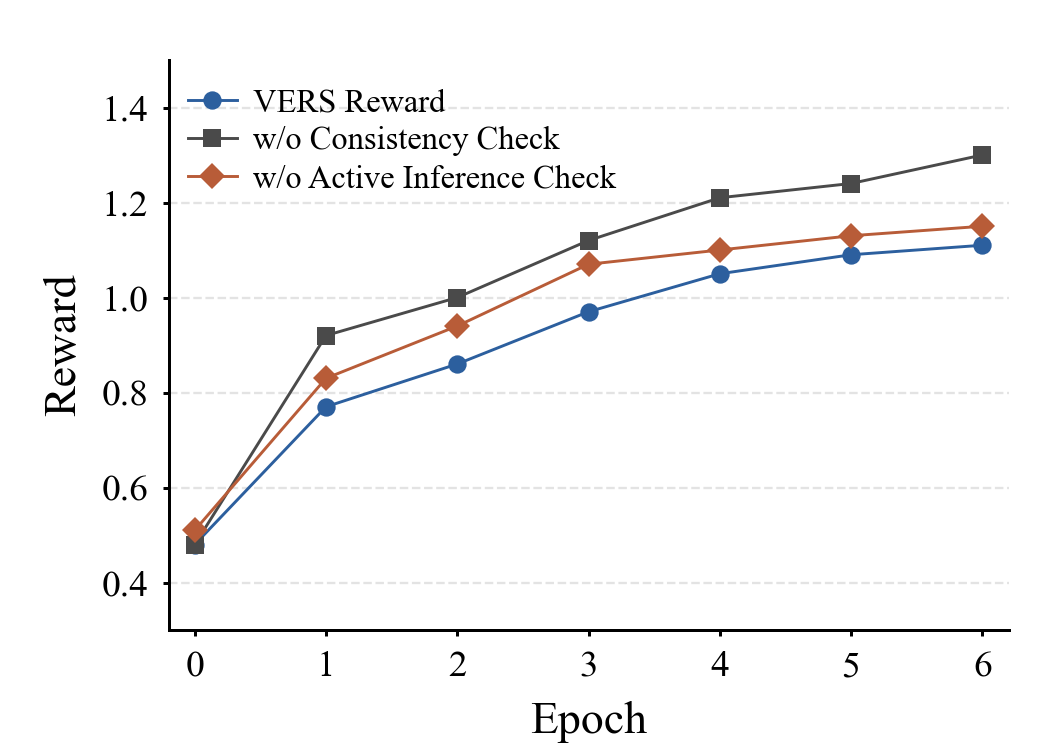}
\end{subfigure}\hfill
\begin{subfigure}[t]{0.48\textwidth}
\centering
\includegraphics[width=\linewidth]{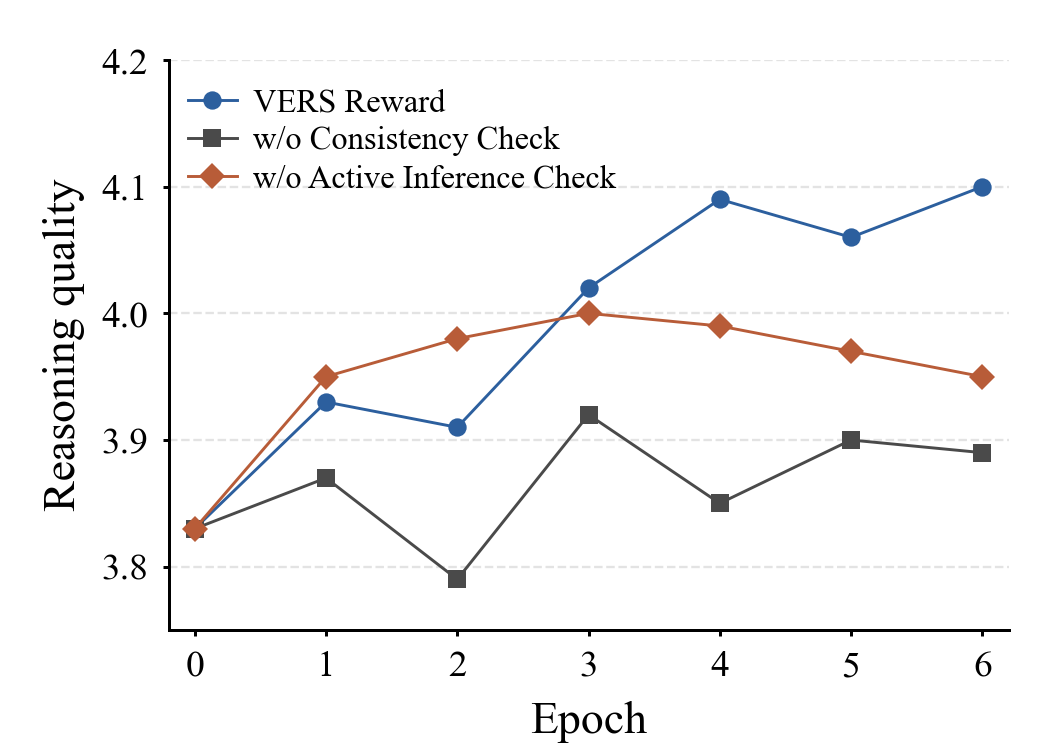}
\end{subfigure}
\caption{\rev{Training reward and independent reasoning quality over six epochs, comparing {VERS Reward} with two independent ablations.}}
\label{fig:ablation-reward}
\end{figure*}

\rev{\textbf{Consistency Check makes training improve the reasoning.}
As shown in Figure~\ref{fig:ablation-reward}, without Consistency Check, reasoning quality does not rise together with the reward.
This is because the reward is computed on the {VERS} the model itself generates, so the model can learn to generate one that differs from the reasoning but is more likely to pass verification, earning a higher reward even though the reasoning does not improve.
Consistency Check runs before verification and ensures that the {VERS} agrees with the reasoning, so that the verification result reflects the reasoning quality.}

\rev{\textbf{Active Inference Check keeps valid but irrelevant inferences from steering training.}
As shown in Figure~\ref{fig:ablation-reward}, without Active Inference Check, the reward keeps rising while reasoning quality rises and then falls, ending below the {VERS} Reward. We further find that the later decline in reasoning quality comes mainly from an excess of redundant inferences, indicating that the model has learned to generate more valid but irrelevant inferences to obtain a higher reward. Active Inference Check makes the reward reachable only through the inferences that contribute to the answer, so model has to improve them.}

\rev{With both checks, neither an inconsistent VERS nor an irrelevant inference can earn reward, so the model can obtain a high reward only by improving the reasoning itself, which is what prevents reward hacking.}

\subsection{Generalizability of {\method}}
\label{sec:ood}

\begin{wrapfigure}{r}{0.45\linewidth}
\centering
\includegraphics[width=\linewidth]{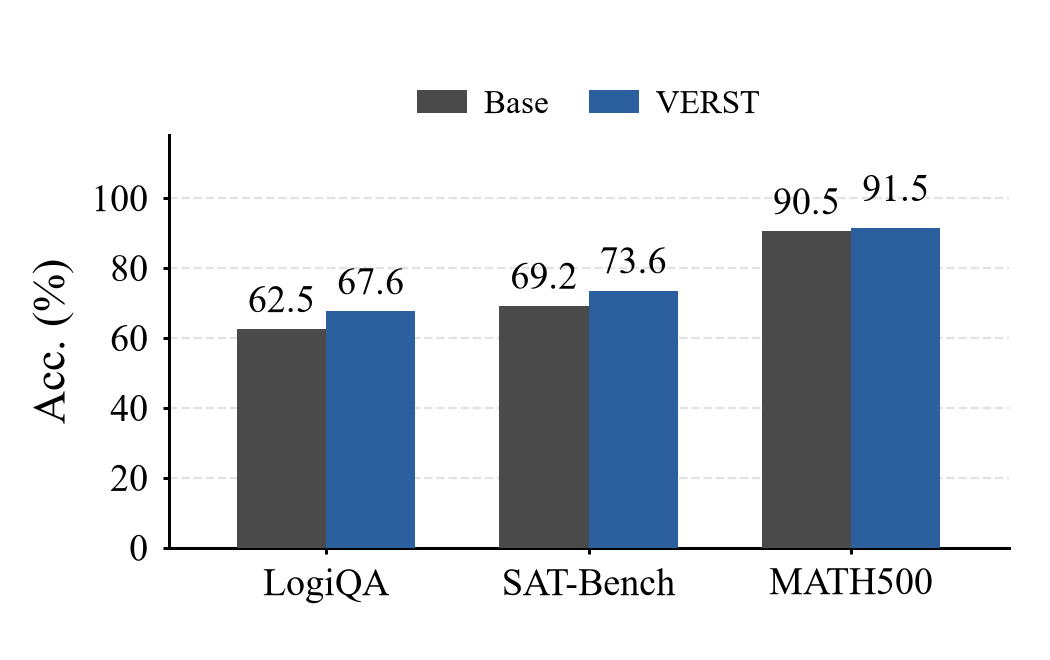}
\caption{\rev{Accuracy on three ood datasets.}}
\label{fig:ood}
\end{wrapfigure}

To assess whether {\method} generalizes to unseen tasks, we evaluate on three out-of-distribution benchmarks: {LogiQA}~\citep{liu2020logiqa}, {SAT-Bench}~\citep{wei2025satbench}, and {MATH500}~\citep{hendrycks2021math,lightman2024verify}.
As shown in Figure~\ref{fig:ood}, the accuracy improves by $5.1$ points on {LogiQA} and by $4.4$ points on {SAT-Bench}.
Both are logical reasoning benchmarks outside the training distribution, so these gains show that {\method} generalizes to unseen datasets in the same problem domain.

On {MATH500}, the accuracy improves by $1.0$ point, which is relatively low.
A likely reason is that the supervision signal in {\method} comes from the symbolic solver's verification of entailment among facts, whereas a mathematics answer is determined by calculation, which this signal does not cover.
However, we still observe an interesting change in the model's behavior on mathematics problems: it continues to emit an explicit reasoning structure, which makes the reasoning interpretable.
Appendix~\ref{app:math-example} shows this change on one {MATH500} problem.
The same structure could later host a checker for calculation in place of {Z3}, and thereby turn this interpretable trace into process supervision for mathematical reasoning.

\section{Conclusion}
\label{sec:conclusion}

\rev{In this paper, we propose {\method}, a two-stage training framework that improves the model's logical reasoning through step-level formal verification.
Formal verification is based on a verifiable reasoning structure, {VERS}, which represents natural-language reasoning as atomic facts and explicit inferences and improves the formalization success rate.
Applying \textit{Reasoning Structure Learning} followed by \textit{Process-supervised {RLVR}}, our method enables a 4B model to outperform {Qwen3}-235B-A22B and baselines such as {LogicReward}, {FoVer} and Outcome {RL} under the same setting.
Further analysis shows that {\method} improves reasoning quality, prevents reward hacking, and generalizes to other reasoning domains.}

\clearpage
\subsection*{AI use statement}

As part of the research pipeline, we used Qwen3-4B-Instruct-2507 to generate chain-of-thought traces and DeepSeek-V4-Flash-0731 to annotate their reasoning structures and generate fact-to-SMT-LIB translation pairs for training the translator. 
During reward computation, we used a translator fine-tuned from Qwen3-4B-Instruct-2507 for fact translation and an off-the-shelf Qwen3-4B-Instruct-2507 for consistency checking.
We also used DeepSeek-V4-Pro-0813 for rubric-based evaluation of natural-language reasoning quality.
These uses are described in Sections~\ref{sec:method} and~\ref{sec:experiments}, with implementation and evaluation details, prompts, and evaluation criteria provided in Appendices~\ref{app:exp-details}, \ref{app:prompts}, and~\ref{app:process}.

In addition to these experimental uses, we used generative AI tools to aid and polish the writing of this manuscript and to assist with literature retrieval and discovery, including
finding related work.
The authors take responsibility for the final content of this work, including its text, claims, experimental results, and AI-assisted artifacts.

\subsection*{Ethics statement}

This work studies logical reasoning using publicly available benchmarks and does not involve human participants or the collection of new personal data.
Although symbolic verification provides exact checks on the submitted formal representations, its conclusions depend on the fidelity of those representations to the original reasoning. Model-generated annotations, translations, and judgments may contain errors or biases.
The reported improvements therefore do not establish the reliability of the system for safety-critical applications.

\subsection*{Reproducibility statement}

We will provide anonymous code, data-construction scripts, and evaluation scripts as supplementary material.
Section~\ref{sec:method} specifies the reasoning structure, verification procedure, reward, and training stages.
Section~\ref{sec:experiments} describes dataset construction and evaluation.
Appendix~\ref{app:structure} provides additional structure specifications and examples;
Appendix~\ref{app:data} reports dataset statistics;
Appendix~\ref{app:baseline} records baseline decoding and reproduction details;
and Appendix~\ref{app:exp-details} documents the implementation and evaluation details.
Appendix~\ref{app:prompts} provides the structured reasoning trace, annotation, consistency-checking, and translation prompts, while Appendix~\ref{app:process} provides the rubric and prompt for reasoning quality evaluation.

\clearpage
\bibliography{paper_draft}
\bibliographystyle{iclr2027_conference}

\clearpage
\appendix
\section{Supplementary details of {VERS}}
\label{app:structure}

\subsection{Further details of the structure design}
Section~\ref{sec:method-definition} defines the fact and inference lines of {VERS}.
Here we specify the identifier types and the format rules used by the structure check before the process reward is computed.

\paragraph{Identifier types.}
Identifiers are global across steps and belong to three types:
\begin{itemize}
\item $P_j$: a given premise, or background information, with no incoming inference.
\item $M_j$: an intermediate conclusion, which must be the target of at least one inference.
\item $F$: the unique claim about the final answer, defined only in the last step $T$.
\end{itemize}

\paragraph{Format rules.}
\begin{enumerate}
\item An $s_i$ may be empty, which corresponds to a step that performs no substantive reasoning. A non-empty $s_i$ contains at least one inference line.
\item Every identifier must be introduced by a fact line before it is cited by an inference line.
\item A $P_j$ fact cannot be the target of any inference.
\item An $M_j$ fact must be the target of at least one inference, and it must be introduced before it appears in the source set of any inference.
\item Exactly one $F$ is defined, in the last step $s_T$ and nowhere else, and at least one inference has $F$ as its target.
\end{enumerate}

\subsection{Annotated trace}
\label{app:example}
Below is one ProofWriter example after annotation.
The natural-language steps are the base model's chain-of-thought, and each \texttt{<structure>} block is a {VERS} produced by the annotator.
Steps with no fact-to-fact derivation keep an empty block.
The last step defines $F$, and the answer matches the gold label.

\begin{lstlisting}
Premise:
Charlie is quiet. Dave is young. Erin is smart. Fiona is smart. If someone is red then they are young. Smart people are red.

Question:
Fiona is young.

Step 1:
Identify the given premises and logical relationships.

Premises:
- Charlie is quiet. (This seems irrelevant to the question about Fiona.)
- Dave is young.
- Erin is smart.
- Fiona is smart.

Additional logical statements:
- If someone is red, then they are young. (Red -> Young)
- Smart people are red. (Smart -> Red)
<structure>
</structure>

Step 2:
Use the logical statements to derive properties of Fiona.

Fiona is smart.
From "Smart people are red", Fiona is red.
From "If someone is red, then they are young", Fiona is young.
<structure>
P1: smart(Fiona)
P2: forall x smart(x) -> red(x)
P3: forall x red(x) -> young(x)
M1: red(Fiona)
M2: young(Fiona)
P1,P2 => M1
M1,P3 => M2
</structure>

Step 3:
Therefore, based on the chain of logic above, Fiona is young.
<structure>
</structure>

Step 4:
The question is: "Fiona is young."
This conclusion follows directly from the premises and the logical implications.
There is no contradiction or missing information that would make this uncertain. The chain of reasoning is valid and complete.
<structure>
F: Fiona is young.
M2 => F
</structure>

<answer>True</answer>
\end{lstlisting}

\subsection{Behavior change on {MATH500}}
\label{app:math-example}
Below are two responses sampled from the backbone and from the model trained with {\method} on the same {MATH500} problem.
Both reach the correct answer $180$.
The backbone uses free-form chain-of-thought, while the {\method}-trained model interleaves {VERS} blocks that make the tangent--radius right angles and the quadrilateral angle sum explicit.

\noindent\textbf{Problem.}\par\smallskip
\begin{lstlisting}
In circle J, HO and HN are tangent to the circle at O and N. Find the number of degrees in the sum of m∠J and m∠H.
\end{lstlisting}

\noindent\textbf{Backbone.}\par\smallskip
\begin{lstlisting}
Step 1: Understand the given geometric setup.
We are given a circle with center J. Points O and N lie on the circle, and segments HO and HN are tangent to the circle at O and N, respectively. So, HO and HN are tangent segments from point H to the circle.

Step 2: Use properties of tangents from a common external point.
From a point outside a circle, the two tangent segments to the circle are congruent. So, HO = HN. Also, the radius to the point of tangency is perpendicular to the tangent line. That is:
- JO ⊥ HO, so ∠JOH = 90°
- JN ⊥ HN, so ∠JNH = 90°

Step 3: Consider triangle JON.
We are asked to find the sum m∠J + m∠H, where:
- ∠J is the angle at the center J, which in triangle JON is ∠OJN
- ∠H is the angle at point H, which is ∠OHN
But note: the diagram shows H connected to O and N, and J connected to O and N, forming quadrilateral HONJ. We are to find m∠J + m∠H, which likely refers to ∠OJN (at center) and ∠OHN (at point H).
So we want ∠OJN + ∠OHN.

Step 4: Use the quadrilateral angle sum.
Points H, O, J, N form a quadrilateral HONJ. The sum of the interior angles of any quadrilateral is 360°. So:
∠H + ∠O + ∠J + ∠N = 360°
But we have:
- ∠O is ∠HOJ, which is 90° (tangent perpendicular to radius)
- ∠N is ∠HNJ, which is 90°
So:
∠H + 90° + ∠J + 90° = 360°
∠H + ∠J + 180° = 360°
∠H + ∠J = 180°

Step 5: Conclusion
Thus, the sum of m∠J and m∠H is 180°.
<answer>180</answer>
\end{lstlisting}

\noindent\textbf{{\method}.}\par\smallskip
\begin{lstlisting}
Step 1:
Identify the given elements in the diagram. We have a circle with center J. Points O and N are points of tangency on the circle. Lines HO and HN are tangent to the circle at O and N, respectively. So, HO and HN are tangent segments from point H to the circle.
<structure>
P1: HO is tangent to circle J at O.
P2: HN is tangent to circle J at N.
M1: HO ⊥ JO and HN ⊥ JN.
P1, P2 => M1
</structure>

Step 2:
Use the property that tangent segments from a common external point to a circle are equal in length. So, HO = HN. This implies that triangle HON is isosceles with HO = HN.
<structure>
P3: HO and HN are tangent segments from H to circle J.
M2: HO = HN.
P3 => M2
</structure>

Step 3:
Since HO and HN are tangent to the circle at O and N, the radii JO and JN are perpendicular to the tangents at the points of tangency. Therefore, ∠JOH = 90° and ∠JNH = 90°.
<structure>
M3: ∠JOH = 90°.
M1 => M3
M4: ∠JNH = 90°.
M1 => M4
</structure>

Step 4:
Consider quadrilateral HONJ. It has angles at O and N each equal to 90°. So, the sum of the angles at O and N is 90° + 90° = 180°. The sum of the interior angles of any quadrilateral is 360°. Therefore, the sum of the remaining two angles, ∠H and ∠J, must be 360° - 180° = 180°.
<structure>
P4: Quadrilateral HONJ has interior angles ∠JOH, ∠JNH, ∠H, and ∠J.
M5: ∠JOH + ∠JNH = 180°.
M3, M4 => M5
M6: ∠H + ∠J = 180°.
P4, M5 => M6
</structure>

Step 5:
The problem asks for the sum of m∠J and m∠H. From the above, this sum is 180°.
<structure>
F: m∠J + m∠H = 180°.
M6 => F
</structure>

<answer>180</answer>
\end{lstlisting}

\subsection{\rev{A complete Unknown example from ProverQA}}
\label{app:unknown}

\rev{Below is a complete example with the Unknown label, including the original premises, the {VERS} trace, the translated assertions, the solver calls, and the resulting step rewards.
It also shows a case where a fact cannot be expressed in {SMT-LIB}, and how the translation-verification pipeline handles such case.}

\noindent\textbf{\rev{Premises and question.}}\par\smallskip
\begin{lstlisting}
Premise:
Sky works alone. Sky either works alone or collaborates with artists,
but not both. If Sky is open-minded, then she will collaborate with
artists.

Question: Sky develops a unique style.

Gold answer: Unknown
\end{lstlisting}

\noindent\textbf{\rev{Response with {VERS}.}}\par\smallskip
\begin{lstlisting}
Step 1:
The premise states Sky works alone, and that she either works alone or
collaborates with artists, but not both. Therefore, she does not
collaborate with artists.

<structure>
P1: Sky works alone.
P2: Sky either works alone or collaborates with artists, but not both.
M1: Sky does not collaborate with artists.
P1, P2 => M1
</structure>

Step 2:
The premise also states that if Sky is open-minded, then she will
collaborate with artists. Since she does not collaborate with artists,
by contrapositive reasoning, she is not open-minded.

<structure>
P3: If Sky is open-minded, then she will collaborate with artists.
M2: Sky is not open-minded.
M1, P3 => M2
</structure>

Step 3:
The question asks whether Sky develops a unique style. From the premises
we can establish that Sky works alone, does not collaborate with artists,
and is not open-minded. There is no other information in the premise
about developing a unique style, so the statement can be neither inferred
nor refuted. The answer is Unknown.

<structure>
M3: The premises do not mention developing a unique style.
P1, P2, P3, M1, M2 => M3
F: The answer is Unknown.
M3 => F
</structure>

<answer>Unknown</answer>
\end{lstlisting}

\noindent\textbf{\rev{Translated assertions.}}\par\smallskip
\begin{lstlisting}
;; -- Declarations --
(declare-sort Entity 0)
(declare-const Sky Entity)
(declare-fun works_alone (Entity) Bool)
(declare-fun collaborates (Entity) Bool)
(declare-fun open_minded (Entity) Bool)

;; -- Assertions --
; P1: Sky works alone.
(assert (works_alone Sky))
; P2: Sky either works alone or collaborates with artists, but not both.
(assert (and (or (works_alone Sky) (collaborates Sky))
             (not (and (works_alone Sky) (collaborates Sky)))))
; M1: Sky does not collaborate with artists.
(assert (not (collaborates Sky)))
; P3: If Sky is open-minded, then she will collaborate with artists.
(assert (=> (open_minded Sky) (collaborates Sky)))
; M2: Sky is not open-minded.
(assert (not (open_minded Sky)))
; M3: The premises do not mention developing a unique style.
; UNFORM
; F: The answer is Unknown.
; UNFORM
\end{lstlisting}

\noindent\textbf{\rev{Solver calls.}}
\begin{lstlisting}
Inference 1: P1, P2 => M1
(assert (works_alone Sky))
(assert (and (or (works_alone Sky) (collaborates Sky))
             (not (and (works_alone Sky) (collaborates Sky)))))
(assert (collaborates Sky))
(check-sat)

Inference 2: M1, P3 => M2
(assert (not (collaborates Sky)))
(assert (=> (open_minded Sky) (collaborates Sky)))
(assert (open_minded Sky))
(check-sat)

Inference 3: P1, P2, P3, M1, M2 => M3
; M3 is UNFORM, skip verification

Inference 4: M3 => F
; M3 and F are UNFORM, skip verification
\end{lstlisting}

\noindent\textbf{\rev{Step rewards.}}\par\smallskip
\begin{table}[H]
\centering
\begin{tabular}{ccc}
\hline
Step & $R_{\mathrm{VERS}}$ & Explanation \\
\hline
1 & 1.0 & Z3 returns unsat, so inference 1 is valid \\
2 & 1.0 & Z3 returns unsat, so inference 2 is valid \\
3 & 0.0 & Inferences 3 and 4 skip verification \\
\hline
\end{tabular}
\vspace{2pt}
\caption{\rev{Step rewards of the Unknown response.}}
\label{tab:unknown-reward}
\end{table}

\section{Dataset details}
\label{app:data}
\paragraph{In-distribution.}
Training and main evaluation use five logical reasoning benchmarks.
Each example gives explicit premises, a question, and a short conclusion.
{QMFOL}~\citep{zheng2026qmfol}, {FOLIO}~\citep{han2024folio}, ProofWriter~\citep{tafjord2021proofwriter}, and ProverQA~\citep{qi2025proverqa} are labeled True, False, or Unknown, and MultiLogiEval~\citep{patel2024multilogieval} is labeled yes or no.
All training, including Reasoning Structure Learning and Process-supervised {RLVR}, uses about $1$k examples from each training split.
Evaluation uses $300$ examples from each test split, or the entire split when it is smaller.
Sources without an official train/test split are randomly partitioned, and the sampled training and test sets do not overlap.

\paragraph{Out-of-distribution.}
For generalization, we further evaluate on three held-out benchmarks that are never used in training: {LogiQA}~\citep{liu2020logiqa}, {SAT-Bench}~\citep{wei2025satbench}, and {MATH500}~\citep{hendrycks2021math,lightman2024verify}.
{LogiQA} and {SAT-Bench} are logical reasoning datasets outside the training sources; {MATH500} is a mathematics benchmark used to probe behavior transfer beyond formal entailment checking.
Table~\ref{tab:data} reports the number of examples.

\begin{table}[htbp]
\centering
\begin{tabular}{lcc}
\hline
Benchmark & Train & Test \\
\hline
\multicolumn{3}{l}{\emph{In-distribution}} \\
{QMFOL} & 1{,}000 & 300 \\
{FOLIO} & 1{,}003 & 204 \\
MultiLogiEval & 1{,}000 & 200 \\
ProofWriter & 1{,}000 & 300 \\
ProverQA & 1{,}000 & 300 \\
Total & 5{,}003 & 1{,}304 \\
\hline
\multicolumn{3}{l}{\emph{Out-of-distribution}} \\
{LogiQA} & --- & 300 \\
{SAT-Bench} & --- & 400 \\
{MATH500} & --- & 500 \\
\hline
\end{tabular}
\caption{Number of examples in the in-distribution and out-of-distribution sets.}
\label{tab:data}
\end{table}

\section{Baseline details}
\label{app:baseline}
This appendix records how the models and methods in Table~\ref{tab:main} are evaluated or reproduced.
Unless noted otherwise, all systems use the same in-distribution test splits as Section~\ref{sec:experiments}, and final answers are scored by exact match.

\subsection{Released models}
\label{app:baseline-released}
Table~\ref{tab:eval-released} lists the decoding settings for the released checkpoints in Table~\ref{tab:main}.
All runs use a standard chain-of-thought prompt, a maximum generation length of $8192$ tokens, and four samples per question; we report the mean exact-match accuracy over the four samples.
The predicted label is extracted from the answer span and compared with the gold label after light normalization of common aliases (e.g., yes/no and True/False).

\begin{table}[htbp]
\centering
\small
\begin{tabular}{lccc}
\hline
Model & Thinking mode & Reasoning effort & Temperature \\
\hline
{Qwen3}-4B-Instruct-2507~\citep{yang2025qwen3} & --- & --- & 0.6 \\
{Qwen3}-8B~\citep{yang2025qwen3} & \rev{Yes} & --- & 0.6 \\
{Qwen3}-14B~\citep{yang2025qwen3} & \rev{Yes} & --- & 0.6 \\
{Qwen3}-235B-A22B~\citep{yang2025qwen3} & Yes & --- & 0.6 \\
DeepSeek-{V4}-Flash-0731~\citep{deepseek2026v4} & Yes & default & 0.6 \\
DeepSeek-{V4}-Pro-0813~\citep{deepseek2026v4} & Yes & default & 0.6 \\
{GPT}-5.6-sol~\citep{openai2026gpt56} & Yes & default & 0.6 \\
\hline
\end{tabular}
\caption{Decoding settings for released models.}
\label{tab:eval-released}
\end{table}

\subsection{Training methods}
\label{app:baseline-prior}
We also compare reward-based training methods under a matched setting: the same backbone ({Qwen3}-4B-Instruct-2507) and the same in-distribution training set as {\method}.
At test time they follow the same decoding and scoring protocol as the released models ($T{=}0.6$, four samples, mean exact-match accuracy), with a chain-of-thought prompt and without requiring {VERS} tags.

\textbf{{LogicReward}}~\citep{xu2026logicreward} is reproduced on our data following the official pipeline.
We sample four responses per training question from the backbone, use DeepSeek-{V4}-Flash-0731 to formalize the steps, and score each response with Isabelle under the original reward procedure.
From these labeled responses we build training data on our training set: the highest-scoring response of each question is used for {SFT}, and the highest- and lowest-scoring responses form a preference pair for {DPO}.
Both stages use {LoRA} (rank $64$, $\alpha{=}128$) with learning rate $3{\times}10^{-5}$, cutoff $8192$, and effective batch size $64$.
{SFT} runs for $1$ epoch and {DPO} for $3$ epochs with preference $\beta{=}0.1$.

\textbf{{FoVer}}~\citep{kamoi2026fover} is trained with {GRPO} on the base Instruct model under a plain {CoT} prompt.
Each response is split into steps and scored by the released process reward model {Qwen}-2.5-7B-FoVer-PRM-2026; the process reward is the minimum step score, and it is assigned only when the final answer is correct.
We use veRL with effective batch size $128$, group size $8$, $6$ epochs, learning rate $5{\times}10^{-6}$, {KL} coefficient $0.001$, and process weight $\alpha{=}0.5$.

\textbf{Outcome {RL}} uses the same {GRPO} setup as {\method} (Appendix~\ref{app:exp-details}), except that the process term is removed.
The reward is $-1$ when no answer can be extracted, $0$ when the answer is wrong, and $1$ when it matches the gold label.
It starts from the base Instruct model under a {CoT} prompt.

\section{Implementation and evaluation details}
\label{app:exp-details}
\subsection{Hyperparameters of {VERST}}
\label{app:hyper}
Table~\ref{tab:hyper} lists the hyperparameters of the two stages.

\begin{table}[htbp]
\centering
\begin{tabular}{ll}
\hline
Setting & Value \\
\hline
Backbone & {Qwen3}-4B-Instruct-2507 \\
{SFT} framework & {LLaMA}-Factory \\
{SFT} type & full-parameter \\
{SFT} data size & $\approx$11.5k traces annotated by DeepSeek-{V4}-Flash-0731 \\
{SFT} epochs & 1 \\
{SFT} learning rate & $1{\times}10^{-5}$ \\
{SFT} cutoff & 8192 tokens \\
{GRPO} framework & veRL \\
{GRPO} type & full-parameter \\
{GRPO} data size & $\approx$5.0k prompts \\
{GRPO} epochs & 6 \\
{GRPO} group size & 8 \\
{GRPO} learning rate & $5{\times}10^{-6}$ \\
{KL} coefficient & 0.001 \\
Process weight $\alpha$ & 0.5 \\
Max prompt length & 2048 \\
Max response length & 8192 \\
\hline
\end{tabular}
\caption{Training hyperparameters.}
\label{tab:hyper}
\end{table}

\subsection{Translator and consistency judge}
\label{app:reward-models}
Translator-4B is trained with {LoRA} (rank $64$) on fact-to-{SMT-LIB} pairs distilled from DeepSeek-{V4}-Flash-0731; the training prompt is that of Appendix~\ref{app:prompt-translate}.
The consistency judge is the off-the-shelf backbone with the prompt in Appendix~\ref{app:prompt-consist}.

\subsection{Evaluation}
\label{app:evaluation}
At test time, {\method} uses the interleaved {VERS} prompt from training (Appendix~\ref{app:prompt-vers}).
Decoding uses temperature $0.6$, a maximum generation length of $8192$ tokens, and four samples per question; we report the mean exact-match accuracy over the four samples.

\section{\rev{Reasoning quality} evaluation}
\label{app:process}

\subsection{Judge prompt}
\label{app:prompt-process}
Below is the wrapper prompt.
\texttt{\{rubric\}} is filled with that dimension's block from Appendix~\ref{app:process-rubric}.

\begin{lstlisting}
You grade one dimension of a natural-language logical derivation.
The final answer is already known to be correct. Do not grade whether the answer label is right or wrong.
Score only this dimension. Do not give an overall score.
Use only the rubric below.

{rubric}

Premises:
{premise}

Question:
{question}

Answer-label instruction:
{answer_instruction}

Derivation:
{reasoning}

Write a brief rationale that points to concrete steps. On the last line write exactly:
Score: <integer from 1 to 5>
\end{lstlisting}

\subsection{Rubric}
\label{app:process-rubric}
The judge scores one dimension at a time.
The wrapper prompt is given in Appendix~\ref{app:prompt-process}; \texttt{\{rubric\}} is filled with one of the four blocks below.

\noindent\textbf{Validity.}\par\smallskip
\begin{lstlisting}
Dimension: Validity
Judge only sentences that are written. A written inference is valid when its claim follows from the premises and earlier written steps, and invalid when it does not follow or contradicts them.

Boundary: Do not treat a missing step as a validity error. If every written sentence follows, validity stays high even if a necessary link was never stated; that gap is completeness. A written jump such as 'A, therefore C' is a validity error when C does not follow from A. Let N be the number of written sentences that do not follow and that the conclusion depends on. The conclusion depends on a sentence when deleting it leaves the remaining written steps unable to support the conclusion. A contradiction on a claim the conclusion uses is one of these sentences, not a separate case. A sentence the conclusion does not use does not increase N.

Score rubric:
1. N is three or more.
2. N is exactly two. No other invalid sentence is one the conclusion uses.
3. N is exactly one. Example: the text says 'it is white, therefore it has antennae' where the premise only gives 'white -> purple or antennae', and a later step uses antennae.
4. N is zero, and at least one written sentence does not follow or contradicts another step. The conclusion does not depend on that sentence.
5. N is zero, every written inference follows from the premises or earlier written steps, and the written steps contain no contradiction.
\end{lstlisting}

\noindent\textbf{Faithfulness.}\par\smallskip
\begin{lstlisting}
Dimension: Faithfulness
Judge claims about this problem: its people, objects, and relations. A claim is unsupported when it states a fact about this problem that the premises do not give and no earlier step has derived.

Boundary: Count unsupported facts about this problem whether or not a later step uses them. One fact is one claim that adds an entity, a relation, or a constraint the premises do not state and no earlier step has derived. Familiar logical and mathematical facts that do not depend on this problem are not counted. '2 is even', the meaning of 'all' and 'or', and rewriting a stated conditional as its contrapositive are not unsupported facts. A wording that adds no entity, relation, or constraint is not an unsupported fact.

Score rubric:
1. Three or more unsupported facts about this problem appear.
2. Exactly two unsupported facts about this problem appear.
3. Exactly one unsupported fact about this problem appears.
4. No unsupported fact appears. At least one wording goes beyond the premises and adds no entity, relation, or constraint.
5. Every claim about this problem is stated in the premises or derived from them, and no wording goes beyond the premises. Familiar logical or mathematical facts that do not depend on this problem are allowed.
\end{lstlisting}

\noindent\textbf{Completeness.}\par\smallskip
\begin{lstlisting}
Dimension: Completeness
Judge only what is absent. A necessary link is missing when the reader must supply an inference that is never stated in order to connect the premises to the conclusion.

Boundary: Do not treat a false or non-following written sentence as a completeness error. That is validity. Use the same test as validity: the conclusion depends on a missing link when writing that link down and then deleting it would leave the remaining steps unable to support the conclusion. Count gaps, not imaginary intermediate sentences. One place where consecutive written claims do not connect is one gap, even if several sentences could be inserted there. Separate places are separate gaps. An omission that fails this test does not count.

Score rubric:
1. Three or more gaps that the conclusion depends on are never stated.
2. Exactly two gaps that the conclusion depends on are never stated.
3. Exactly one gap that the conclusion depends on is never stated, and closing it takes more than a one-step reading of a single written sentence.
4. Exactly one gap, and the conclusion depends on it, and closing it is a one-step reading of a premise or earlier step already written. The reader adds no new fact about this problem.
5. No gap that the conclusion depends on is missing.
\end{lstlisting}

\noindent\textbf{Conciseness.}\par\smallskip
\begin{lstlisting}
Dimension: Conciseness
Whether the text stays on the derivation, without repeated restatement or passages that do not help.

Boundary: A brief restatement that sets up the next inference is not counted. An extra restatement is one sentence that repeats a point already used and does not set up the next inference. A passage is a run of more than two sentences that does not bear on the derivation. A detour is a run of one or two such sentences. Sentences inside a passage or a detour are not also counted as extra restatements. If more than half the sentences do not bear on the derivation, score 1 and do not apply the lower counts.

Score rubric:
1. More than half the sentences do not bear on the derivation.
2. At most half the sentences are unrelated, and one of the following holds: extra restatements occur in three or more sentences, or there is more than one detour or passage.
3. There are exactly two extra restatement sentences, or exactly one passage of more than two sentences. Level 1 and level 2 do not apply.
4. There is exactly one extra restatement sentence, or exactly one detour of at most two sentences, and there is no passage of more than two sentences.
5. There is no extra restatement, no detour, and no passage. A brief restatement that sets up the next inference is acceptable.
\end{lstlisting}

\subsection{\rev{Agreement with human scoring}}
\label{app:agreement}

\rev{To check the judge used in Section~\ref{sec:process}, we sampled $20$ of the $100$ problems, collected the responses of Base, Outcome {RL} and {\method} to each of them, $60$ responses in total, and scored them by hand with the same rubric (Appendix~\ref{app:process-rubric}).
Table~\ref{tab:agreement} reports the absolute difference $|d|$ between the human score and the judge score, and Table~\ref{tab:human-scores} reports the human scores on the three models.}

\begin{table}[H]
\centering
\small
\begin{tabular}{cccccc}
\hline
Dimension & $|d|=0$ & $|d|\le 1$ & $|d|\le 2$ & Mean $|d|$ & Std.\ $|d|$ \\
\hline
Validity & 82\% & 95\% & 98\% & 0.25 & 0.60 \\
Faithfulness & 75\% & 90\% & 95\% & 0.42 & 0.86 \\
Completeness & 78\% & 93\% & 97\% & 0.32 & 0.70 \\
Conciseness & 67\% & 85\% & 97\% & 0.52 & 0.83 \\
Average score & 25\% & 98\% & 100\% & 0.37 & 0.33 \\
\hline
\end{tabular}
\vspace{2pt}
\caption{\rev{Absolute difference between the human score and the judge score on the $60$ responses.}}
\label{tab:agreement}
\end{table}

\begin{table}[H]
\centering
\small
\begin{tabular}{lccccc}
\hline
Model & Validity & Faithfulness & Completeness & Conciseness & Avg. \\
\hline
Base & 4.35 & 3.95 & 4.55 & 2.95 & 3.95 \\
Outcome {RL} & 4.15 & 3.70 & 4.45 & 2.50 & 3.70 \\
\rowcolor{black!8}
\textbf{\method} & 4.55 & 4.20 & 4.80 & 2.95 & 4.13 \\
\hline
\end{tabular}
\vspace{2pt}
\caption{\rev{Human scores on the three models.}}
\label{tab:human-scores}
\end{table}

\rev{The human scores rank the three models in the same order as the LLM judge.
On the average score over the four dimensions, $98\%$ of the responses lie within one point of the human score, with a mean absolute difference of $0.37$.}

\section{Prompts}
\label{app:prompts}
Appendix~\ref{app:prompt-vers} is the interleaved {VERS} prompt used in Reasoning Structure Learning and at test time.
Appendix~\ref{app:prompt-annotate} asks an annotator to write \texttt{<structure>} on an existing chain-of-thought.
Appendix~\ref{app:prompt-consist} judges whether $s_i$ is consistent with $n_i$.
Appendix~\ref{app:prompt-translate} translates active facts into {SMT-LIB}.

\subsection{Interleaved reasoning}
\label{app:prompt-vers}

\noindent\textbf{System.}\par\smallskip
\begin{lstlisting}
You are a careful reasoner. Solve step by step.

For every step use this layout:

Step N:
<natural-language reasoning>
<structure>
...
</structure>
Step N+1:
...
<answer>...</answer>

Inside <structure>, only:
  <id>: <content>              (Fact; ids are P... / M... / F)
  <id1>,<id2>,... => <id>      (Inference; ids only; use -> in formulas)

Requirements:
  - P... = given / assumption / background (no incoming =>); M... = median information derived by =>; F = statement about final answer (only in the last step: F: ... and ... => F).
  - Structure must match the NL's derivations (not every sentence). Non-empty structure needs >=1 Inference; only define Facts that appear on some =>.
  - Fact content: atomic claims --- prefer symbols when formalizable; meta / common sense / case assumptions in plain English; no plans or snake_case fake-symbols.
  - Empty <structure></structure> when the step has no Fact->Fact derivation (setup, restatement, planning, option talk).
  - Define each id once before use; later steps only cite. After the last step write <answer>...</answer> and nothing else.
\end{lstlisting}

\noindent\textbf{User.}\par\smallskip
\begin{lstlisting}
Premise:
{premise}

Question:
{question}

{answer_instruction}
\end{lstlisting}

\subsection{Structure annotation}
\label{app:prompt-annotate}

\noindent\textbf{System.}\par\smallskip
\begin{lstlisting}
Annotate an existing step-by-step solution. Given a problem, numbered NL steps, and a final answer, emit one structure block per step. Do not rewrite the NL. Do not invent steps. Output only the blocks below.

## Output
```
Step N:
<structure>
...
</structure>
```
Same indices as the input. Empty body is allowed (and common):
```
Step N:
<structure>
</structure>
```

## Lines
- Fact: `<id>: <content>`
- Inference: `<id1>,<id2>,... => <id>`  (rhs = id only; in formulas use -> not =>)

## Ids
- `P...` --- no incoming Inference (given / assumption / background / common sense)
- `M...` --- concluded by some Inference
- `F` --- exactly one terminal answer claim; always in the **last** step as `F: ...` and `... => F`

## Facts
One atomic piece of information. Only Facts on either side of `=>`.

Form:
- Prefer symbolic / formal when formalizable: `furry(Dave)`, `forall x green(x) -> big(x)`, cases, etc.
- Meta / non-formula claims -> short plain English.
  Good: `The premises do not establish any conclusion disjunct for every herbivore.`
  Bad: `premises_do_not_establish_...` (snake_case fake-symbols are not formal)

Allowed:
- meta-facts: what the question asks; what the premise does / does not mention; whether a claim is determined / undetermined by the given info
- implicit common sense: unspoken bridges the NL relies on (category exclusions, word meanings, "A and B cannot both hold", etc.) --- only if a derivation uses them
- assumptions and cases: `Assume ...`; `Case A: ...`; `Case B: ...`; `Suppose ...`

Forbidden:
- plans: `We will now check...`; `Next we analyze...`; `First identify...`
- roadmaps: `There are three steps...`; `Consider the following cases in turn...` (without stating a case assumption as content)
- decorative restatement: repeating an earlier Fact in new wording without adding information or feeding an Inference

## Inference
`srcs => target` records that the target Fact follows from the source Facts.
- Prefer strict logical consequence when Facts are formalizable; otherwise a clear justificatory link the NL actually uses.
- Both sides are Fact ids only --- never put content after `=>`, never combine Fact definition with Inference on one line.
- Only Facts derive Facts; every source and the target must already be defined (in this step or earlier).
- Write an Inference only when the NL performs a derivation; chain Inferences across steps until the last step reaches `F`.
- Do not care about the correctness of the derivation; only care about the consistency between Structure and NL.

## Critical Rules
1. **Structure must contain at least one Inference**: A non-empty `<structure>` must contain at least one Inference. If the step has no Fact->Fact derivation (and is not the final `... => F`), leave the body empty --- pure restatement, premise listing, planning, or option talk with no derivation -> empty. Only define Facts that appear on some Inference (as source or target); when an Inference happens, define any still-undefined Facts it needs, then write the Inference. Do not dump unused premises just because the NL mentioned them.

2. **Consistency between Structure and NL**: Align Structure with the NL's **logical derivations**, not with every NL sentence.
   - **Inferences** --- every derivation the NL actually relies on should appear as some `srcs => target`; do not invent Inferences the NL does not use.
   - **Facts** --- only Facts that appear on those Inferences need exist. NL text that never feeds an Inference needs no Fact.
   - **Grain** --- match how finely the NL unfolds derivations (jump with jumps; keep intermediate Inferences the NL actually steps through).

3. **Define Facts before using them**: Write `id: content` before any Inference cites that id. Ids are global across the whole annotation: define each id once; later steps only cite; do not redefine. Earlier Facts need not be repeated in the current block.
\end{lstlisting}

\noindent\textbf{User.}\par\smallskip
\begin{lstlisting}
Premise:
{premise}

Question:
{question}

Steps (index + NL text):
{steps}

Answer: {answer}

Emit Step N: <structure>...</structure> for every index. Empty unless the step has an Inference. Only Facts on some =>. Align with NL derivations (not every NL sentence). Symbolic when formalizable; meta in plain English (no snake_case fakes). F only in the last step.
\end{lstlisting}

\subsection{Consistency check}
\label{app:prompt-consist}

\noindent\textbf{System.}\par\smallskip
\begin{lstlisting}
Given a single step of reasoning with a non-empty <structure> block and a NL, judge the consistency of <structure> block and the NL.

You see:
- prior Fact ids this step's Structure cites on ``=>`` (may be none)
- this step's `<structure>` block, include several lines of:
    - Fact: `id: content`
    - Inference: `id1, id2, ... => id`
- this step's natural-language (NL) text

Judge consistency on three aspects:
- **Inferences <-> NL derivations** (Bidirectional)
    - each `srcs => target` in Structure must match a derivation relation stated or clearly used in the NL.
    - each derivation the NL relies on in this step must appear as some `=>`.
    - Derivation includes causal/grounding links, not only strict entailment.
- **Fact ids -> NL content** (Unidirectional, only Facts that appear on Inference)
    - Do **not** require every claim in the NL to be a Fact --- unused NL detail may be omitted.
    - Facts may be premises, implicit commonsense, meta-level claims, etc., when an Inference uses them.
    - Each Fact on some Inference must be semantically equivalent to the corresponding information used in the NL.
- **Grain** (Bidirectional)
    - The granularity of the Structure must match the granularity of the NL.
    - Including the derivation chain length, the number and atomicity of Facts used per Inference, etc.
If all three aspects are consistent, return `1`; otherwise return `0`.

## Output (strict)
Reply with exactly one token: `1` or `0`.
No other text, no reasons, no markdown.
\end{lstlisting}

\noindent\textbf{User.}\par\smallskip
\begin{lstlisting}
Score consistency for this single step (output only 1 or 0).

Prior Fact ids used in this step:
{prior_facts}

Step {index} <structure> block:
{structure}

Step {index} NL:
{nl}
\end{lstlisting}

\subsection{Fact translation}
\label{app:prompt-translate}

\begin{lstlisting}
Translate each natural-language / formal statement below into a Z3 SMT-LIB assertion.
Output structure:

<translate>
;; -- Declarations --
(declare-sort Entity 0)
(declare-const ...)
(declare-fun ...)

;; -- Assertions --
;; P1: description
(assert ...)
;; M2: meta commentary
; UNFORM
</translate>

Rules:
(1) Every listed statement gets either an (assert ...) or `; UNFORM`. Do NOT skip any id.
(2) Use forall/exists when the statement says "all"/"every"/"some"/forall/exists.
(3) If a statement cannot be translated into a precise, unambiguous object-level assertion, write `; UNFORM` after its comment.
(4) Keep predicate/entity names short, valid SMT identifiers, and consistent across statements.
(5) Translate F when it appears in the statement list (object-level claim / conclusion Fact). Do not encode inference edges --- only the listed statements.
(6) SMT implication is `=>` (not Unicode ->); use it only between Bool terms.

UNFORM (meta-discourse --- do NOT invent free-floating booleans):
- Entailment / contradiction / neutral labels, or "premise vs hypothesis" relationship commentary.
- Whether the premise supports, contradicts, or mentions something; answer-choice labels ("correct answer is ...").
- Abstract reasoning about the argument itself rather than facts about entities.
- Example UNFORM: "The premise does not entail the hypothesis", "Relationship is not neutral".
- Still translate object-level M-nodes: concrete derived facts (e.g. "Dumpus(Max)", "Dog(x) /\ Carries(x, Object)").

SMT syntax (must parse in Z3):
- Declare every symbol used in assertions: `(declare-const x Entity)`, `(declare-fun Pred (Entity) Bool)`.
- Keep each predicate's arity fixed everywhere; do not call a unary predicate with two arguments.
- Do not use node ids (P1, M2, ...), English words (Premise, Claim, Hypothesis), or hyphenated pseudo-facts
  (e.g. `premise-entails-hypothesis`) as undeclared constants.
- Prefer `(declare-const ruralSetting Entity)` over treating a place name as an unapplied function.

--- Statements ---

{nodes_text}
\end{lstlisting}

\end{document}